\documentclass{article}
\usepackage{spconf,amsmath,graphicx}

\usepackage{enumitem}
\setlist{nosep, leftmargin=14pt}

\usepackage{mwe} 

\usepackage{booktabs}
\usepackage{multirow}
\usepackage[table]{xcolor}

\usepackage{float}
\usepackage{url}

\title{Point Taken, Nuclei Missed: Evaluating Vision-Language Models for Ki67-Stained Nucleus Detection}
\name{\begin{tabular}{c}
Ana Beatriz Vieira$^{1,*}$ \qquad Sara P. Oliveira$^{2}$ \qquad Diana Montezuma$^{3}$ \qquad João Fraga$^{3}$ \\ \qquad Jaime S. Cardoso$^{4}$ \qquad Arlindo L. Oliveira$^{1}$
\end{tabular}}

\address{\begin{tabular}{c}
$^{1}$ INESC-ID / Instituto Superior Técnico, Universidade de Lisboa, Lisboa, Portugal \\
     $^{2}$ The Netherlands Cancer Institute, Amsterdam, The Netherlands \\
     $^{3}$ IMP Diagnostics, Porto, Portugal \\
     $^{4}$ INESC-TEC / Faculdade de Engenharia da Universidade do Porto, Porto, Portugal \\[4pt]
     {\normalsize $^{*}$Corresponding author: anabeatrizvieira@tecnico.ulisboa.pt}
\end{tabular}}

\begin{document}
%
\maketitle
\begin{abstract}
Vision-language models (VLMs) can localize objects described in natural language, but they have been evaluated mostly on natural images with few, well-separated objects. Can they detect nuclei in pathology images, where a single image contains hundreds of them? We address this question using Ki67-stained breast cancer immunohistochemistry images, in which nuclei often touch or overlap and staining intensity varies from dark brown to light blue, making Ki67-positive and Ki67-negative nuclei difficult to separate. We evaluate five recent VLMs with strong object detection performance in a zero-shot setting and compare them with K-CLUE, a recent nucleus-specialized segmentation and clustering method that requires no Ki67 training annotations. Each model is queried separately for Ki67-positive and Ki67-negative nuclei using four prompt variants, and the predicted points are matched to the ground-truth point annotations. WeVisOne-VL-2B achieves precision comparable to K-CLUE and correctly classifies 97\% of successfully localized nuclei. However, the VLMs miss a substantial fraction of nuclei, and their recall falls further behind K-CLUE as nucleus count increases. Tiled inference, which reduces the number of nuclei per query, increases recall for all models but does not close the gap with K-CLUE. Exhaustive detection, rather than stain classification, remains the main limitation of the evaluated VLMs on this task.
\end{abstract}

\section{Introduction}
Ki67 is a nuclear protein expressed in proliferating cells, and its proliferation index is a routine prognostic marker in breast cancer~\cite{Davey2021}. Measuring this index in immunohistochemistry (IHC) images requires counting and classifying hundreds of nuclei. Manual assessment is time-consuming and subject to interobserver variability, motivating automated methods that typically rely on annotated training data.

Recent vision-language models (VLMs) can localize objects specified in natural language by returning points or bounding boxes~\cite{Sapkota_2026}, and some count objects by pointing to each instance~\cite{Deitke_2025_CVPR}. However, most evaluations focus on grounding a single referred object rather than detection, which requires enumerating every instance of a category, and in zero-shot detection on natural images, missed objects are the dominant error, especially for small objects and categories with many instances~\cite{11441350}. Detection-oriented models such as LocateAnything~\cite{wang2025locateanything}, Rex-Omni~\cite{Jiang_2026_CVPR}, and WeVisOne-VL~\cite{liang2026wevisone} are trained to return every instance of a queried category, but they have not been evaluated on microscopy images.

In pathology, VLMs such as Quilt-LLaVA~\cite{Seyfioglu2023QuiltLLaVAVI}, Patho-R1~\cite{zhang2025patho}, and PathChat~\cite{lu2024pathchat} have been adapted mainly for visual question answering and diagnosis, and the authors of PathChat list precise counting and localization of objects as tasks the model does not yet support~\cite{lu2024pathchat}. Moreover, pathology VLMs retain much of their answer accuracy without image input~\cite{zhang2026}, so accurate answers do not imply accurate grounding. Localization approaches such as PathVG~\cite{ZhoChu_PathVG_MICCAI2025} and PathMR~\cite{zhang2025pathmr} target tissue regions or nucleus masks in H\&E images. Exhaustive nucleus detection and stain classification in IHC images, where nuclei touch or overlap and weak staining blurs the distinction between brown and blue nuclei, therefore remains untested.

In this work, we evaluate this capability on Ki67-stained breast cancer images from BCData~\cite{10.1007/978-3-030-59722-1_28}, assigning each detected nucleus a Ki67-positive or Ki67-negative label without distinguishing tumor from non-tumor nuclei. We test five general-purpose and detection-oriented VLMs in a zero-shot setting and compare them with K-CLUE~\cite{vieirakclue}, a clustering-based method that does not require training on the target task. 
We also analyze how detection depends on the number of nuclei per image and whether tiled inference reduces the gap.

\section{Methodology}
\subsection{Dataset}
We use the 402 test tiles of BCData~\cite{10.1007/978-3-030-59722-1_28}, with annotations extended by pathologists to include non-tumor nuclei. Each tile is \(640 \times 640\) pixels, acquired at 40\(\times\) magnification with a resolution of \(0.2239\,\mu\mathrm{m}\)/pixel, and contains an average of 185 annotated nuclei (range 46--451). Across the set, 32.3\% of nuclei are Ki67-positive.

\subsection{Vision-language models}
We evaluate Molmo2-8B~\cite{Clark_2026_CVPR}, LocateAnything-3B~\cite{wang2025locateanything}, Rex-Omni-3B~\cite{Jiang_2026_CVPR}, and the 2B and 4B versions of WeVisOne-VL~\cite{liang2026wevisone}. All models are used with their publicly released weights and without fine-tuning. Each model is asked to return one point per nucleus. Predicted coordinates are rescaled to image pixels, and outputs that cannot be parsed are treated as containing no detections. 

Each model receives two queries per image, one for each class, written in the model's native pointing or detection template. Because the outputs are sensitive to how the target is named, we run each model with four prompt variants: ``brown cells''/``blue cells'', ``brown cell''/``blue cell'', ``brown nuclei''/``blue nuclei'', and ``brown nucleus''/``blue nucleus''. We report the mean and standard deviation over these variants. To evaluate detection without stain classification, we also run each model with a single query per image for ``cells'' or ``nuclei'', without a stain color. Decoding is greedy (temperature 0) with a limit of 8192 output tokens. All experiments were run on a single NVIDIA A100 80\,GB GPU.

We also considered pathology-specific VLMs. Patho-R1-3B~\cite{zhang2025patho} returned diagnostic text without coordinates when used with its reasoning prompt, and a degenerate sequence of coordinates without it, so we exclude it from the evaluation. NuNext~\cite{shui2026nunextreframingnucleusdetection} and SmartPath-R1~\cite{xu2025versatilepathologycopilotreasoning} output nucleus coordinates, but they were trained only on H\&E images, and their code and weights were not available at the time of writing.

\subsection{K-CLUE baseline}
We compare the VLMs with K-CLUE~\cite{vieirakclue}, from our previous work. It segments nuclei with Cellpose-DINOv3 without fine-tuning, encodes each nucleus with a frozen ConvNeXt-V2 Tiny, and clusters the whitened features of all test nuclei into two groups, labeling the one with higher mean DAB optical density as Ki67-positive. Since K-CLUE uses supervised nucleus segmentation and the whole test set, we treat it as a nucleus-specialized reference rather than a zero-shot competitor.

\subsection{Evaluation}
Predictions from both class-specific queries are pooled and matched one-to-one to ground-truth nuclei using Hungarian matching, with a maximum distance of \(3\,\mu\mathrm{m}\), approximately the mean nuclear radius in the dataset. If a nucleus is detected by both queries, only one prediction can be matched, and the other is counted as a false positive. For class-specific evaluation, a matched prediction is a true positive if its label agrees with the annotation. A label disagreement counts as a false positive for the predicted class and a false negative for the ground-truth class. Unmatched predictions and annotations count as false positives and false negatives, respectively. We compute precision, recall, and F1-score for each class and repeat the evaluation ignoring class labels to distinguish localization errors from classification errors. For each VLM, we report the mean and standard deviation across four prompt variants. K-CLUE is evaluated once because it does not use prompts.

\section{Results and Discussion}
Table~\ref{tab:models} shows the end-to-end results. K-CLUE has the highest F1-score for both classes. The best VLM, WeVisOne-VL-2B, reaches a similar or higher precision (89.56\% vs.\ 84.03\% for Ki67-positive and 88.91\% vs.\ 88.76\% for Ki67-negative nuclei), but its recall is 21.5 and 36.1 points lower. As a result, the best VLM F1-scores (76.40\% and 70.50\%) are 9.6 and 17.5 points below those of K-CLUE. Increasing the matching tolerance to 4 and 5\,\(\mu\)m raises the recall of the VLMs by at most 4 percentage points, and K-CLUE remains the best method for both classes. K-CLUE also takes 9\,s per image, compared with 16--36\,s for the VLMs.

\begin{table*}[!ht]
    \caption{End-to-end Ki67-positive and Ki67-negative cell detection and classification on BCData using Hungarian matching with a $3\,\mu\mathrm{m}$ tolerance. Values are mean $\pm$ std over four text prompts (``blue/brown cell'', ``cells'', ``nucleus'', ``nuclei'').}
    \label{tab:models}
    \centering
    \small
    \begin{tabular}{lc ccc ccc}
        \toprule
        \textbf{Model} & \textbf{Class} & \textbf{P(\%)$\uparrow$} & \textbf{R(\%)$\uparrow$} & \textbf{F1(\%)$\uparrow$} & \textbf{P (Tiled) (\%)$\uparrow$} & \textbf{R (Tiled) (\%)$\uparrow$} & \textbf{F1 (Tiled) (\%)$\uparrow$} \\
        \midrule
        \multirow{2}{*}{Molmo2-8B} & Ki67+ & 88.23 $\pm$ 1.19 & 45.88 $\pm$ 9.68 & 59.94 $\pm$ 9.13 & 83.68 $\pm$ 2.17 & 56.45 $\pm$ 12.48 & 66.91 $\pm$ 10.11 \\
        & Ki67- & 80.30 $\pm$ 1.07 & 35.30 $\pm$ 5.99 & 48.83 $\pm$ 6.02 & 72.92 $\pm$ 2.59 & 56.68 $\pm$ 8.97 & 63.46 $\pm$ 5.97 \\
        \midrule

        \multirow{2}{*}{LocateAnything-3B} & Ki67+ & 83.64 $\pm$ 3.85 & 56.35 $\pm$ 2.58 & 67.32 $\pm$ 2.89 & 65.48 $\pm$ 0.97 & 65.22 $\pm$ 1.92 & 65.32 $\pm$ 0.47 \\
        & Ki67- & 42.24 $\pm$ 4.13 & 17.36 $\pm$ 1.75 & 24.50 $\pm$ 1.66 & 45.62 $\pm$ 5.16 & 29.70 $\pm$ 1.70 & 35.82 $\pm$ 0.90 \\
        \midrule

        \multirow{2}{*}{Rex-Omni-3B} & Ki67+ & 37.50 $\pm$ 4.61 & 57.91 $\pm$ 6.06 & 45.51 $\pm$ 5.22 & 41.73 $\pm$ 4.08 & 66.50 $\pm$ 4.38 & 51.24 $\pm$ 4.10 \\
        & Ki67- & 26.59 $\pm$ 0.56 & 39.29 $\pm$ 2.83 & 31.70 $\pm$ 1.22 & 46.63 $\pm$ 3.57 & 47.23 $\pm$ 3.55 & 46.92 $\pm$ 3.47 \\
        \midrule

        \multirow{2}{*}{WeVisOne-VL-2B} & Ki67+ & \textbf{89.56} $\pm$ 1.41 & 66.64 $\pm$ 1.20 & 76.40 $\pm$ 0.45 & \textbf{86.99} $\pm$ 1.86 & \textbf{67.80} $\pm$ 2.47 & \textbf{76.16} $\pm$ 1.12 \\
        & Ki67- & \textbf{88.91} $\pm$ 1.76 & 51.07 $\pm$ 1.58 & 64.85 $\pm$ 0.88 & \textbf{90.65} $\pm$ 0.18 & 60.01 $\pm$ 1.50 & 72.20 $\pm$ 1.07 \\
        \midrule

        \multirow{2}{*}{WeVisOne-VL-4B} & Ki67+ & 79.51 $\pm$ 4.04 & 61.18 $\pm$ 0.85 & 69.14 $\pm$ 2.07 & 82.25 $\pm$ 1.15 & 67.31 $\pm$ 0.81 & 74.03 $\pm$ 0.70 \\
        & Ki67- & 83.60 $\pm$ 3.65 & 61.03 $\pm$ 2.19 & 70.50 $\pm$ 1.76 & 87.22 $\pm$ 0.81 & \textbf{63.61} $\pm$ 2.65 & \textbf{73.54} $\pm$ 1.63 \\
        \midrule

        \multirow{2}{*}{K-CLUE} & Ki67+ & 84.03 & \textbf{88.14} & \textbf{86.03} & - & - & - \\
        & Ki67- & 88.76 & \textbf{87.20} & \textbf{87.97} & - & - & - \\
        \bottomrule
    \end{tabular}
\end{table*}

To separate detection from classification errors, we also evaluate the predictions with the class label ignored, so that a point is correct if it matches any annotated nucleus (Table~\ref{tab:detection}). WeVisOne-VL-2B reaches a precision similar to that of K-CLUE (91.72\% vs.\ 90.80\%), but a recall of only 57.72\%, compared with 91.15\%. For all VLMs except Rex-Omni, recall increases by less than 5 points when the label is ignored, so most of the difference with K-CLUE comes from undetected nuclei rather than from wrong labels.

\begin{table}[H]
    \centering
    \small
    \setlength{\tabcolsep}{2.2pt}
    \caption{Detection-only results (class label ignored). Values are mean $\pm$ std over the four prompt variants.}
    \label{tab:detection}
    \begin{tabular}{lccc}
        \toprule
        \textbf{Model} & \textbf{Precision(\%)$\uparrow$} & \textbf{Recall(\%)$\uparrow$} & \textbf{F1-score(\%)$\uparrow$} \\
        \midrule
        Molmo2-8B & 85.47 $\pm$ 0.89 & 39.78 $\pm$ 7.22 & 54.01 $\pm$ 7.10 \\

        LocateAnything-3B & 64.46 $\pm$ 4.69 & 31.99 $\pm$ 1.02 & 42.70 $\pm$ 1.00 \\

        Rex-Omni-3B & 39.66 $\pm$ 0.17 & 59.46 $\pm$ 2.02 & 47.57 $\pm$ 0.66 \\

        WeVisOne-VL-2B & \textbf{91.72} $\pm$ 1.17 & 57.72 $\pm$ 1.61 & 70.83 $\pm$ 0.92 \\

        WeVisOne-VL-4B & 88.29 $\pm$ 3.56 & 65.59 $\pm$ 1.60 & 75.23 $\pm$ 1.45 \\

        K-CLUE & 90.80 & \textbf{91.15} & \textbf{90.98} \\
        \bottomrule
    \end{tabular}
\end{table}

\begin{figure}[!ht]
    \centering
    \includegraphics[width=\linewidth]{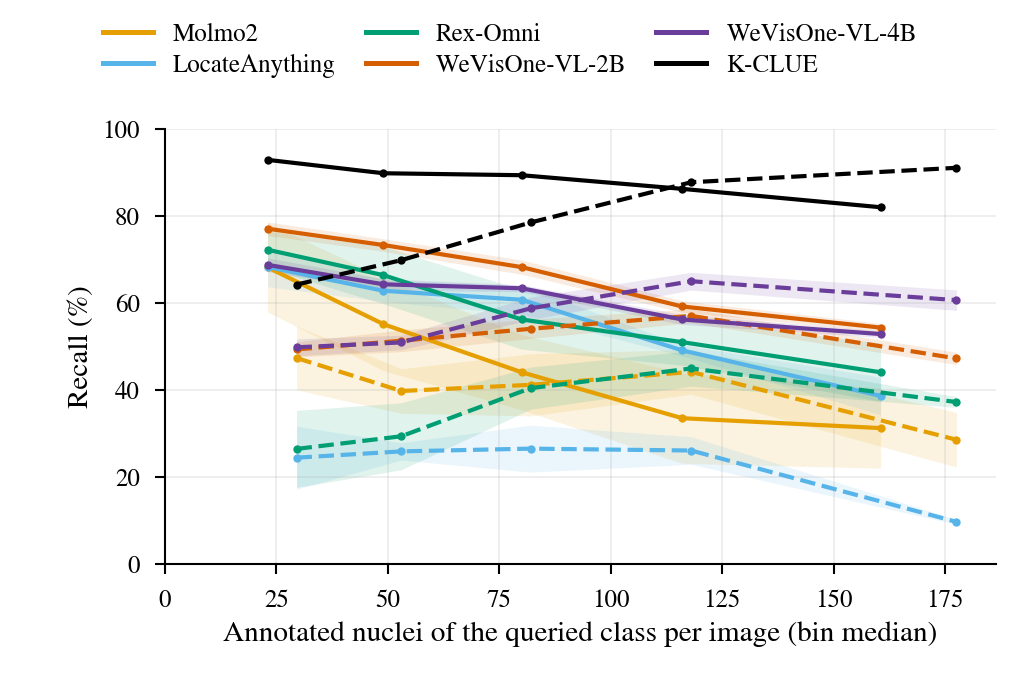}\\[-0.5em]
    \includegraphics[width=\linewidth]{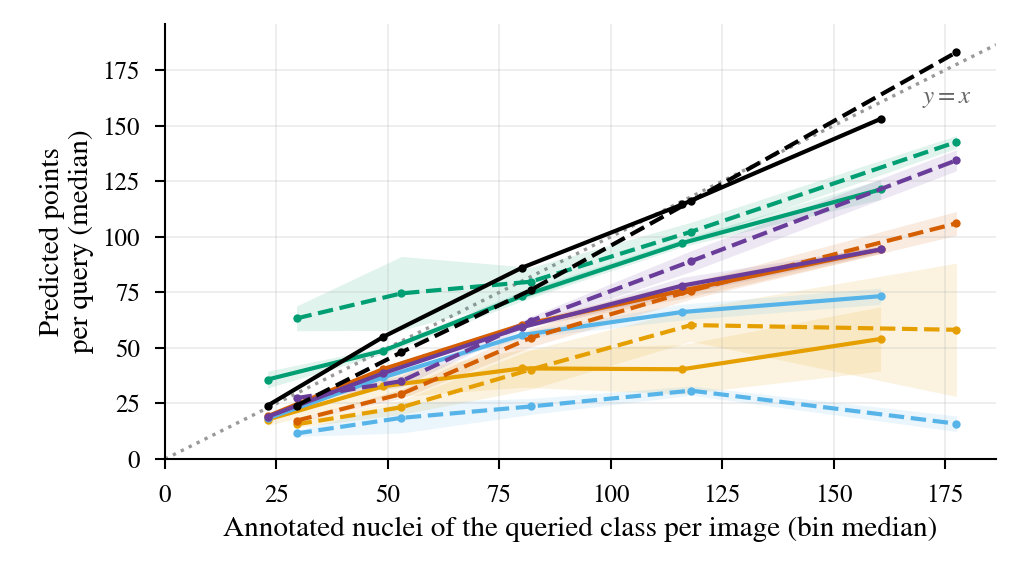}
    \caption{Recall (top) and median predicted points per query (bottom) versus annotated nuclei. Results are grouped into five quantile bins shared by both classes. Recall is computed across all nuclei in each bin and averaged over four prompts. Shaded areas show the standard deviation across prompts. Solid lines mark Ki67+ nuclei and dashed lines Ki67- nuclei.}
    \label{fig:recall_points}
\end{figure}

The number of missed nuclei also depends on how many nuclei the image contains (Figure~\ref{fig:recall_points}). For both classes, the recall gap between WeVisOne-VL-2B and K-CLUE grows with nucleus count, from about 15 points in images with fewer nuclei to about 30 in those with more. For Ki67-positive nuclei, recall decreases more rapidly for the VLMs than for K-CLUE. For Ki67-negative nuclei, K-CLUE's recall increases with nucleus count, while VLM recall remains stable or initially increases before declining at the highest counts. Since the bins are defined by the number of nuclei of the queried class, they may also differ in the proportion of Ki67-positive and Ki67- nuclei, potentially affecting detection performance. K-CLUE's predicted counts closely follow the annotated counts, whereas the VLMs generally predict fewer points, with the difference increasing as nucleus count grows. Rex-Omni is an exception in images with fewer nuclei, where it produces more predictions than annotations, consistent with its low precision.

\begin{figure*}[!ht]
    \centering
    \includegraphics[width=\linewidth]{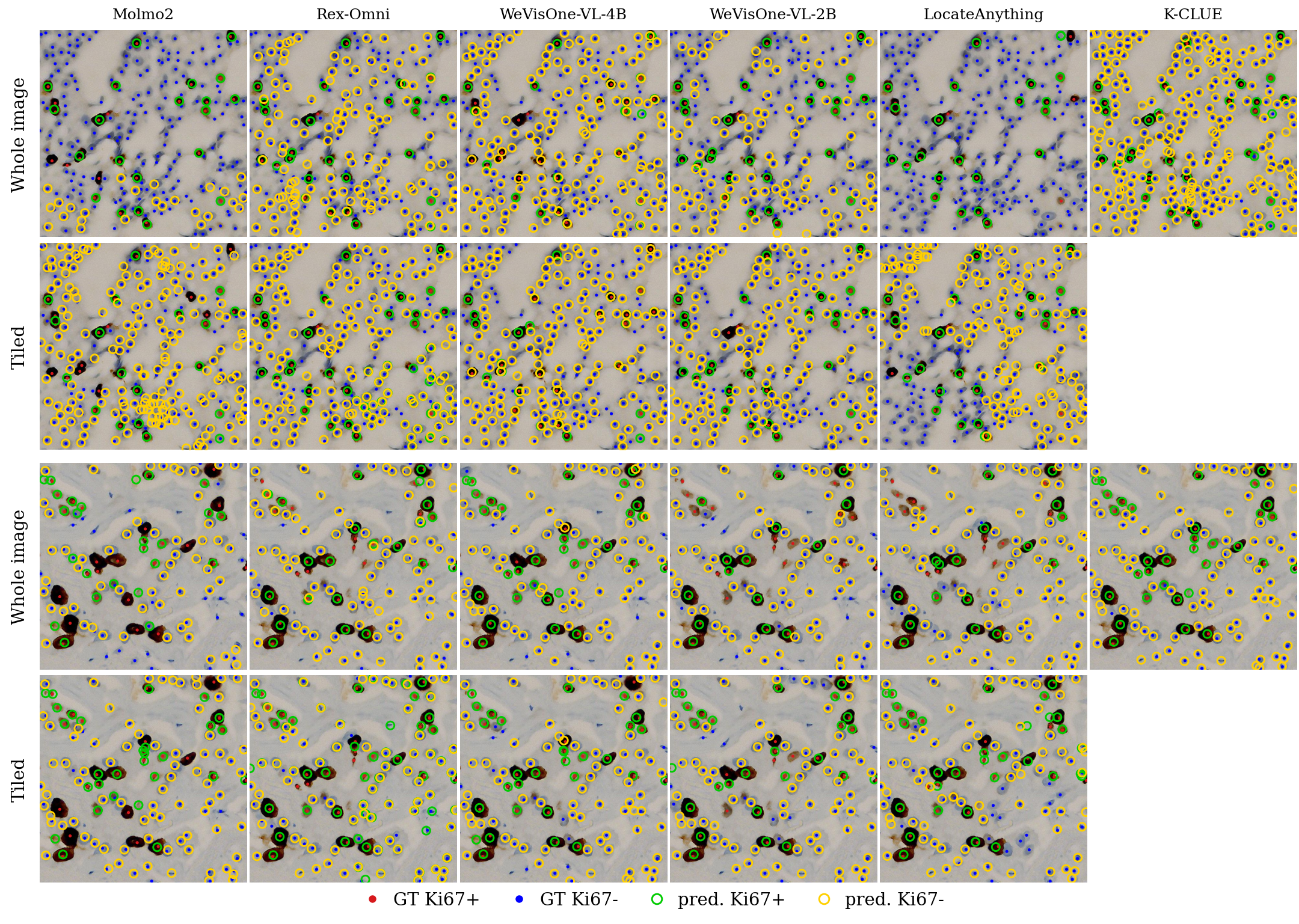}
    \caption{Qualitative comparison of nucleus detection across VLMs and K-CLUE on two BCData test images, illustrating the differences in detection coverage between whole-image and tiled inference.}

    \label{fig:examples}
\end{figure*}

The remaining VLMs also show specific limitations. Rex-Omni predicts 111,512 points, and 60\% of them are not matched to an annotated nucleus. Its recall also increases by about 14 points when the label is ignored, so it assigns the wrong class to many of the nuclei it finds. More than a third of the points predicted by LocateAnything are not matched to a nucleus, and it detects only 31.99\% of the nuclei. The number of points predicted by Molmo2 increases with the number of nuclei but levels off at around 55--60 points per query in the denser images (Figure~\ref{fig:recall_points}), which limits its recall. Its recall for Ki67-positive nuclei also varies by \(\pm\)9.68 points across the four prompt variants.

Since recall decreases in images with more nuclei, we also evaluate tiled inference, a common strategy for crowded images. Each \(640 \times 640\) image is divided into four overlapping \(352 \times 352\) crops, with a 64-pixel overlap. Each crop is processed independently, and only predictions within its \(320 \times 320\) quadrant are retained. Tiling increases recall for all models and both classes (Table~\ref{tab:models}), with the largest gains for Molmo2, particularly for Ki67-negative nuclei (+21.4 percentage points). Rex-Omni also benefits, especially in Ki67-negative precision (+20 points). However, the best tiled F1-scores (76.16\% for Ki67-positive and 73.54\% for Ki67-negative nuclei) remain 9.9 and 14.4 points below K-CLUE, respectively. Figure~\ref{fig:examples} shows predictions on two test images.

\section{Conclusion}
We evaluated five recent VLMs on zero-shot detection of Ki67-positive and Ki67-negative nuclei in breast cancer IHC images, containing 185 nuclei per image on average. WeVisOne-VL-2B achieved precision comparable to K-CLUE and the highest VLM F1-score for Ki67-positive nuclei, while WeVisOne-VL-4B achieved the highest for Ki67-negative nuclei. Their F1-scores remained 9.6 and 17.5 percentage points below K-CLUE, respectively. When class labels were ignored, recall increased by less than 5 points for all VLMs except Rex-Omni, indicating that missed nuclei, rather than incorrect stain classification, account for most of the performance gap. This gap increased with the number of nuclei per image, while Molmo2's predictions leveled off at around 55--60 points per query. 

Tiled inference increased recall for all VLMs, with the largest gains for Molmo2, which suggests that processing smaller image regions partially mitigates missed detections. However, the best tiled F1-scores, achieved by WeVisOne-VL-2B for Ki67-positive nuclei and WeVisOne-VL-4B for Ki67-negative nuclei, remained 9.9 and 14.4 percentage points below K-CLUE, respectively. Their recall also remained 20 to 24 points lower. Overall, the evaluated VLMs can localize and classify stained nuclei with high precision, but exhaustive detection remains a substantial limitation, even with tiled inference.

\section{Compliance with ethical standards}
This research study was conducted retrospectively using human subject data made available in open access by BCData. Ethical approval was not required, as confirmed by the license associated with the open-access data.

\section{Acknowledgments}
{\sloppy
This work was supported by national funds through Funda\c{c}\~ao para a Ci\^encia e a Tecnologia, I.P.\ (FCT) under projects UID/50021/2025 (DOI: \url{doi.org/10.54499/UID/50021/2025}) and UID/PRR/50021/2025 (DOI: \url{doi.org/10.54499/UID/PRR/50021/2025}), and Center for Responsible AI (C628696807-00454142).
\par}


\bibliographystyle{IEEEbib}
\bibliography{refs}

\end{document}